\documentclass[runningheads]{llncs}
\usepackage{amssymb}

\usepackage{amsmath}
\usepackage{booktabs}
\usepackage{multirow}
\usepackage{caption}
\usepackage{float}

\usepackage[table]{xcolor}
\usepackage[T1]{fontenc}
\usepackage{graphicx}

\begin{document}
\title{Visual Grounding and Explainability for Prompt-Driven Radiology Report Generation}
\titlerunning{Visual Grounding for  Radiology Report Generation}
%

\author{Nafisa Islam Rifa\inst{1}}
\authorrunning{N. I. Rifa}
\institute{University of Greenwich, London, UK\\
\email{nafisaislamrifa@gmail.com}}

\maketitle   
\begin{abstract}
Vision-language models can help automate radiology report generation, but generated reports do not always accurately reflect the abnormalities visible in an X-ray. In this paper, we propose a parameter-efficient framework combining a frozen RAD-DINO vision encoder, a spatial adapter, and a 4-bit quantized Qwen2.5-3B language model with LoRA adaptation for report generation and visual grounding. We evaluate report generation on IU X-Ray and report generation and grounding on an abnormal-only subset of PadChest-GR. We compare localization with Grad-CAM, HiResCAM, and Score-CAM, alongside simple spatial baselines. Results show that the framework can generate reports and syntactically valid bounding boxes with few trainable parameters; however, substantial report under-generation and weak visual alignment remain. Simple spatial priors also outperform some CAM methods on localization metrics, highlighting the importance of appropriate baselines when evaluating visual explanations. Our findings demonstrate that plausible radiological text and valid grounding syntax do not necessarily imply faithful image-specific grounding.
\end{abstract}
\section{Introduction}
Automated radiology report generation can reduce the workload of radiologists and support faster diagnosis \cite{li2023unify}. However, fully fine-tuning large Vision-Language Models (VLMs) requires substantial computational resources. Parameter Efficient Fine-Tuning (PEFT) \cite{hu2021lora} provides a more practical alternative by adapting large models with fewer trainable parameters and lower training costs. Although recent VLMs can generate high-quality reports, good text generation alone does not guarantee that the reports are based on the actual abnormalities in an X-ray. Medical VLMs may learn dataset patterns and language shortcuts instead of using true visual evidence, making reliable visual grounding important for clinical trust \cite{Tanida_2023}. To address this gap, we jointly evaluate report generation and spatial grounding against annotated abnormalities.

Our contributions are:
\begin{itemize}
    \item We develop a parameter-efficient radiology VLM combining a frozen
    RAD-DINO encoder, a spatial adapter, and a 4-bit LoRA-adapted
    Qwen2.5-3B decoder for report generation and spatial grounding.
    Beyond report generation, we use this framework to empirically audit
    whether explicit grounding preserves image-specific visual information.

    \item We introduce explicit coordinate-token supervision for jointly
    learning radiology report generation and visual grounding, where
    ground-truth bounding boxes are encoded as discrete coordinate tokens
    and optimized jointly with report text.

    \item We develop an evaluation framework for auditing the visual
    grounding and explainability of generated reports. Generated bounding
    boxes are quantitatively evaluated against reference regions using
    IoU-based localization metrics, while gradient, perturbation, and
    prior-based attribution methods are independently compared using
    spatial overlap and relevance measures.
\end{itemize}
\section{Related Work}
 \paragraph{\textbf{Visual Grounding and Explainability}:}

Visual grounding (VG) is important for radiology report generation because it can help reduce hallucinations and reliance on language shortcuts. Early methods used object detectors or annotated bounding boxes to link image regions with text \cite{Tanida_2023}. More recent methods learn image-text relationships using contrastive learning \cite{li2023unify}, medical knowledge graphs \cite{li2023dynamic}, and reinforcement learning \cite{bose2026visualalignmentmedicalvisionlanguage}. Other approaches link words directly to image regions \cite{wu2023radfm} or use attention constraints to focus on relevant anatomical areas \cite{hyland2023maira}.  Explainability methods such as Grad-CAM~\cite{selvaraju2017grad} and HiResCAM \cite{draelos2020use} can also provide inaccurate localization maps \cite{arun2021assessing}, while Score-CAM~\cite{wang2020scorecam} can improve faithfulness but requires more computation.
\paragraph{\textbf{Prompt-Driven Radiology Report Generation}:}
 Liu et al. \cite{liu2024bootstrapping} use a Q-Former with step-by-step prompts to align visual features with clinical reasoning. MAIRA-2 \cite{bannur2024maira2groundedradiologyreport} introduced grounded reporting with task-specific prompts and coordinate-based localization of individual findings.Similarly, locally grounded
vision-language training has been explored using grounding prompts and
location tokens \cite{Santiesteban_2024_BMVC}.In our framework, two separate  prompts support report generation and coordinate-based visual grounding, respectively with a  PEFT implementation.

\section{Methodology}
\begin{figure*}[t]
    \centering
    \includegraphics[width=1.0\textwidth]{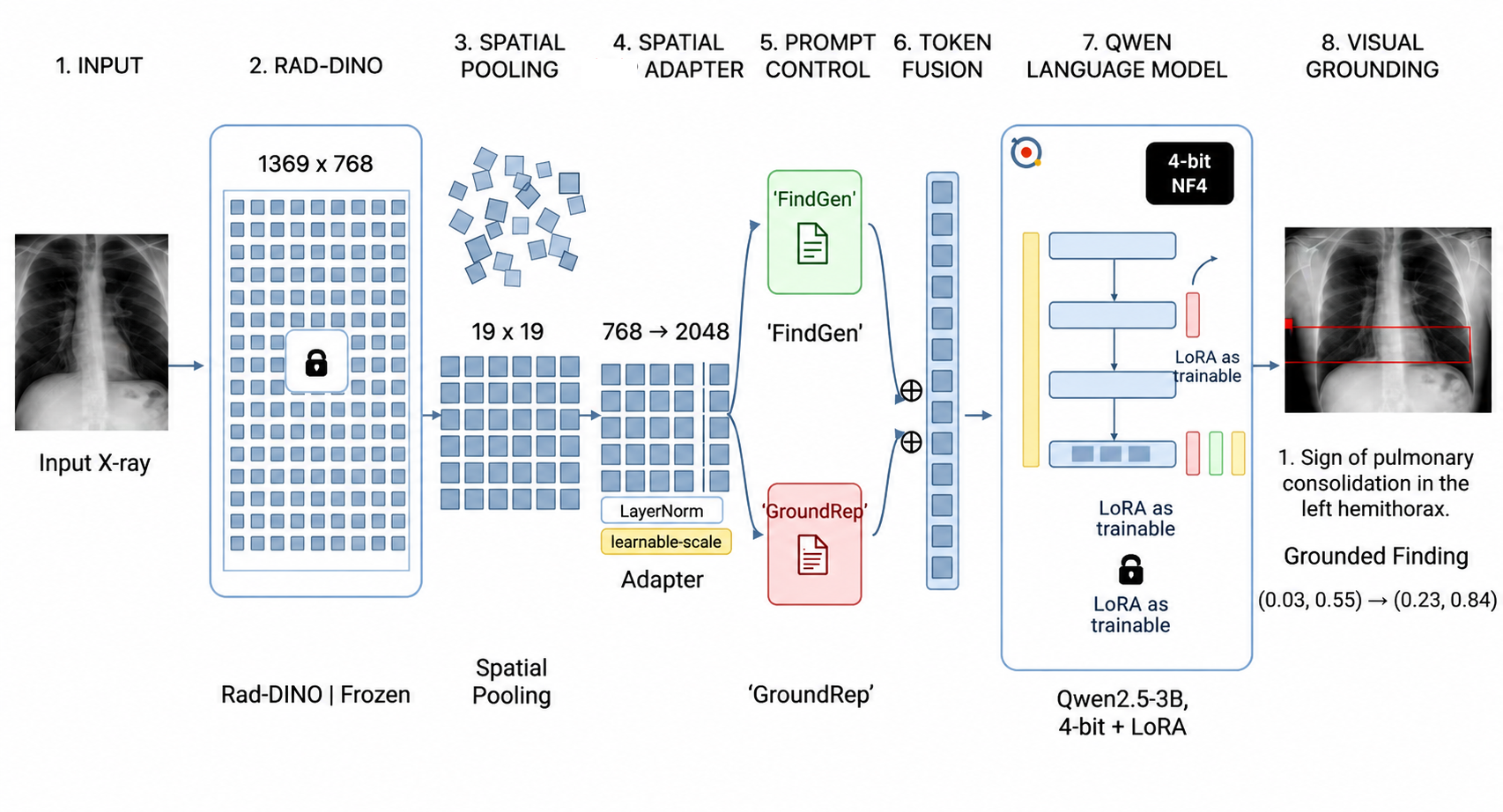}
   \caption{Overview of the proposed vision-language framework for grounded chest X-ray report generation, combining frozen RAD-DINO visual features, spatial pooling and adaptation, prompt-controlled token fusion, and a 4-bit LoRA-adapted Qwen2.5-3B language model for report generation and visual grounding.}
    \label{fig:arch}
\end{figure*}

We propose a parameter-efficient vision--language framework for automated
radiology report generation with explicit spatial grounding, as shown in
Figure~\ref{fig:arch}. Given a chest
X-ray image $I$, a frozen RAD-DINO encoder~\cite{perezgarcia2024rad-dino}
extracts spatial visual representations, which are projected into the
language-model embedding space using a lightweight Spatial Adapter.
The resulting visual tokens are then combined with textual instructions and
processed by a quantized Qwen2.5-3B language model~\cite{bai2023qwen}
adapted using LoRA~\cite{hu2021lora}.

\paragraph{\textbf{Visual Encoding and Spatial Adaptation}:}
The RAD-DINO encoder is kept frozen during training.
RAD-DINO~\cite{perezgarcia2024rad-dino} produces $1369$ patch tokens with
embedding dimension $768$. To retain spatial information while reducing the
sequence length, the patch features are adaptively pooled to a $19\times19$
grid, resulting in $361$ visual tokens:
\begin{equation}
Z_p \in \mathbb{R}^{361\times768}.
\end{equation}

 Our approach directly preserves the spatial arrangement
of the visual tokens. A Spatial Adapter projects these features into the
$2048$-dimensional hidden space of Qwen2.5-3B:
\begin{equation}
Z_v = \gamma \, \mathrm{LN}(W Z_p + b),
\end{equation}
where b a bias, LN is layer normalization,$W \in \mathbb{R}^{768 \times 2048}$ is a single linear projection, and $\gamma$ is a learnable scalar initialized to $1/\sqrt{d}$ and d=2048 the hidden size of Qwen2.5-3B.
\paragraph{\textbf{Instruction design}:}
\label{sec:prompts}
 Prompts follow the Qwen2.5 chat template so that
the language model's instruction-following prior is preserved rather than
overwritten. A shared system message establishes the clinical role:

\begin{verbatim}
<|im_start|>system
You are an expert radiology assistant tasked with interpreting a
chest X-ray study.<|im_end|>
\end{verbatim}

Two user instructions then select the objective. \textsc{FindGen} requests
report text only:

\begin{verbatim}
<|im_start|>user
Provide a description of the findings in the radiology study. Each
finding should be described as a self-contained plain-text
sentence.<|im_end|>
<|im_start|>assistant
\end{verbatim}

\noindent \textsc{GroundRep} additionally requests localisation, and specifies
the fallback for findings that cannot be grounded:

\begin{verbatim}
<|im_start|>user
Provide a description of the findings in the radiology study. Each
finding should be described as a self-contained plain-text sentence.
If the finding is groundable, locate it in the image with bounding
boxes indicating all locations where it can be seen. Otherwise
generate just the ungrounded finding.<|im_end|>
<|im_start|>assistant
\end{verbatim}

Visual tokens $Z_v$ are prepended to the embedded prompt, so the model attends
to image and instruction jointly from the first generated token.



\paragraph{\textbf{Parameter-Efficient Language Adaptation}:}

 Qwen2.5-3B is loaded
using 4-bit NF4 quantization and adapted with Low-Rank Adaptation (LoRA)
~\cite{hu2021lora}. Thus, only the Spatial Adapter and LoRA parameters
are optimized.

The visual tokens $Z_v$ are concatenated with the textual instruction and
provided to the language model, which generates the radiology report
autoregressively. Given a target sequence
$Y=(y_1,\ldots,y_T)$ containing both report text and ground-truth
coordinate tokens, the model is trained autoregressively using teacher
forcing. Thus, coordinate tokens are directly supervised during training
alongside the report text:
\begin{equation}
\mathcal{L}_{\mathrm{LM}}
=
-\sum_{t=1}^{T}
\log P(y_t\mid y_{<t},Z_v).
\end{equation}

\paragraph{\textbf{Spatially Grounded Generation}:}

To jointly learn report generation and localization, the target sequence
contains both textual findings and their corresponding bounding-box
coordinates. We augment the tokenizer with discrete coordinate tokens
\[
\{<x_0>,\ldots,<x_{31}>,<y_0>,\ldots,<y_{31}>\},
\]
together with \texttt{<obj>}, \texttt{</obj>}, \texttt{<box>}, and
\texttt{</box>} markers. A bounding box
$b=(x_1,y_1,x_2,y_2)$ is normalized to $[0,1]$ and quantized into
$32$ coordinate bins:
\begin{equation}
q(v)=
\mathrm{clip}
\left(
\mathrm{round}(v(N-1)),0,N-1
\right),
\qquad N=32.
\end{equation}

The resulting target representation follows the format
\[
\texttt{<obj> finding text <box><x><y><x><y></box>}.
\]
The coordinate tokens are therefore learned through the same
autoregressive objective as the textual tokens. During inference,
constrained decoding restricts the vocabulary within a \texttt{<box>}
sequence to enforce the valid
\texttt{<x><y><x><y>} structure, while the actual coordinate values remain
predicted by the model.
\section{Experimental Design}
\paragraph{\textbf{Dataset and Evaluation Metrics}:}
\label{sec:setup}
Experiments are conducted on the IU X-Ray dataset~\cite{demner2016preparing}
and PadChest-GR~\cite{padchestgr} that contains $4{,}555$ studies and $10{,}479$
radiologist-authored finding sentences, of which $6{,}217$ ($59.3\%$) have
bounding boxes. Images are converted from 16-bit to 8-bit after linear
rescaling. Patient-level, abnormality-stratified splitting yields
$3{,}643/456/456$ studies for training, validation, and test respectively, with
approximately $68.0\%$ abnormal studies in each split and no patient overlap.
The grounding model is trained on the abnormal subset
($2{,}479/310/310$ studies). The resulting study-level dataset splits are
summarised in Table~\ref{tab:splits}. For both datasets, studies were grouped
by report hash before splitting to prevent leakage between images sharing the
same report. Evaluation focuses on NLG metrics (BLEU, ROUGE-L, METEOR) and
visual grounding using IoU-based localization metrics (mIoU, IoU$>0.1$,
IoU$>0.25$), together with qualitative spatial-grounding analysis.
\begin{table}[H]
\centering
\caption{Study-level dataset splits. PadChest-GR is split at patient level with
abnormality stratification; the grounding model is trained and evaluated on the
abnormal-only subset (approximately 68\% of each split). Totals refer to the
splits actually used in this work (IU X-ray full, PadChest-GR abnormal subset).}
\label{tab:splits}
\begin{tabular}{lrrrr}
\toprule
Dataset & Train & Validation & Test & Total \\
\midrule
IU X-ray                          & 1,964 & 252 & 265 & 2,481 \\
PadChest-GR (full)                & 3,643 & 456 & 456 & 4,555 \\
PadChest-GR (abnormal subset)     & 2,479 & 310 & 310 & 3,099 \\
\midrule
Total used                        & 4,443 & 562 & 575 & 5,580 \\
\bottomrule
\end{tabular}
\end{table}
\paragraph{\textbf{Implementation Details}:}
Training used a single NVIDIA T4 (16GB) with FP16, AdamW (weight decay $0.01$), and 3 epochs. A micro-batch size of 1 with 8-step gradient accumulation gave an effective batch size of 8. Learning rate is  $2\times10^{-6}$  for LoRA  and $5\times10^{-5}$ for the Spatial Adapter for both datasets, with 3\% warm-up, cosine decay, and gradient clipping at 1.0.
Of $3.2$B total parameters, $61.6$M are trainable ($2.1\%$): LoRA $59.87$M, Spatial Adapter $1.58$M, and coordinate token embeddings $0.14$M.

\section{ Evaluation}
Table~\ref{tab:nlg_results} compares decoding strategies on the two test sets. On IU X-ray, sampled decoding achieves the highest BLEU-1 ($35.48$), BLEU-4 ($8.91$), and METEOR ($31.27$), while also producing much greater diversity ($81.5\%$ uniqueness; Distinct-1 $244$). Greedy decoding gives slightly higher ROUGE-L ($30.96$)  but only $5.7\%$ of its reports are unique.Thus, the relatively high IU X-ray scores partly reflect repeated, templated reports rather than strong image-conditioned generation. Sampling reduces this repetition and produces more input-dependent outputs, although this can lower exact reference-overlap metrics.

PadChest-GR scores are considerably lower for three main reasons. First, the
grounding split contains only abnormal studies, and the reference reports
consist of finding-specific sentences describing particular abnormalities.
Therefore, unlike IU X-ray, there is no dominant normal-report template that
the model can easily reproduce. Second, the model under-generates: its reports
contain an average of only $3.47$ words, compared with $14.57$ words in the
reference reports. This greatly limits the possible n-gram overlap, even when
the generated content is partially correct. After a complete finding sentence,
the next-token probabilities are $P(\texttt{<box>}) = 0.23$,
$P(\texttt{</obj>}) = 0.22$, and $P(\texttt{<|im\_end|>}) = 0.19$, showing
that the model often assigns substantial probability to ending the report
after a single finding. Third, a small number of generations contain no
parsable finding text, so a fixed placeholder string is scored instead; this
further reduces overlap and uniqueness under greedy decoding. Constrained
decoding increases uniqueness from $2.26\%$ to $62.58\%$ and Distinct-1 from
$1.18$ to $23.23\%$ by enforcing the
$\texttt{<x><y><x><y>}$ bounding-box grammar. However, it does not prevent the
model from ending the report too early, so BLEU and ROUGE-L remain low.
Overall, the PadChest-GR results mainly reflect under-generation and weak
image-specific conditioning, rather than the decoding strategy alone.

\begin{table}[t]
\centering
\caption{NLG performance under different decoding strategies on the IU X-ray and PadChest-GR
test sets. Greedy decoding selects the highest-probability token, whereas sampled decoding
uses stochastic sampling. Constrained decoding additionally enforces the required bounding-box
token grammar.}
\label{tab:nlg_results}

\resizebox{\columnwidth}{!}{%
\begin{tabular}{llrrrrrr}
\toprule
Dataset & Decoding & BLEU-1 & BLEU-4 & ROUGE-L & METEOR &
Uniqueness & Distinct-1 \\
\midrule

\multirow{3}{*}{IU X-ray}
& Greedy
& 32.73 & 8.05 & 30.96 & 29.94
& 5.70 & 51.00 \\

& \textbf{Sampled}
& \textbf{35.48} & \textbf{8.91} & 29.59 & \textbf{31.27}
& \textbf{81.50} & \textbf{244.00} \\

\midrule

\multirow{2}{*}{PadChest-GR}
& Constrained(Greedy)
& 0.48 & 0.09 & 8.93 & 3.54
& 2.26 & 1.18 \\

& Constrained(Sampled)
& 0.63 & 0.08 & 6.38 & 3.26
& 62.58 & 23.23 \\

\bottomrule
\end{tabular}%
}
\end{table}
\begin{table}[t]
\centering
\caption{Localization performance across decoder-based grounding and attribution-based baselines. Decoder-based methods evaluate predicted bounding boxes, whereas attribution methods evaluate spatial relevance maps against reference boxes. $N$ is the number of evaluated studies, and \emph{Boxes} is the number of scored regions, \emph{Mean Area} is the mean normalised area of the scored region, \emph{Inverted} is the percentage of predicted boxes with $x_2 \le x_1$ or $y_2 \le y_1$; IoU is computed after coordinate normalisation.}
\label{tab:localization_comparison}

\resizebox{\columnwidth}{!}{%
\begin{tabular}{llrrrrrrrr}
\toprule
Type & Method & $N$ & Boxes & mIoU & IoU$>0.1$ & IoU$>0.25$ & Mass-in-Box & Mean Area & Inverted (\%) \\
\midrule
\multirow{2}{*}{Decoder}
& Free (Sampled) & 100 & 17 & \textbf{0.1167} & \textbf{41.18} & \textbf{17.65} & -- & 0.0954 & \textbf{11.76} \\
& Constrained & 100 & 82 & 0.1074 & 38.75 & 17.50 & -- & 0.0933 & 34.15 \\
\midrule
\multirow{7}{*}{Attribution}
& Grad-CAM    & 237 & 711 & 0.0483 & 18.57 & 4.64 & 0.1194 & 0.0890 & -- \\
& HiRes-CAM   & 237 & 711 & 0.0349 & 13.78 & 2.81 & 0.1184 & 0.0491 & -- \\
& Score-CAM   & 237 & 365 & 0.0527 & 18.36 & 7.40 & 0.0599 & 0.1111 & -- \\
& Uniform     & 237 & 237 & 0.0997 & 31.22 & 10.13 & 0.1175 & 0.7955 & -- \\
& Centre prior & 237 & 237 & 0.1596 & 50.63 & 25.32 & 0.1906 & 0.2637 & -- \\
& Lung prior  & 237 & 474 & 0.1189 & 42.83 & 18.57 & 0.1712 & 0.1242 & -- \\
& Edge  & 237 & 709 & 0.0706 & 26.09 & 7.48 & 0.1247 & 0.1760 & -- \\
\bottomrule
\end{tabular}%
}
\end{table}
Table~\ref{tab:localization_comparison} compares decoder- and attribution-based localization. For decoder grounding, free and constrained decoding achieve similar mIoU ($0.1167$ vs.\ $0.1074$), but constrained decoding produces far more scorable boxes ($82$ vs.\ $17$) by enforcing the \texttt{<x><y><x><y>} grammar. However, inverted boxes increase from $11.76\%$ to $34.15\%$, showing that syntactic constraints ensure coordinate order but not geometric validity. Thus, the higher free-decoding mIoU should be interpreted cautiously because it is based on very few valid boxes.

For attribution methods, the centre prior performs best (mIoU $0.1596$), followed by the lung prior ($0.1189$), while Grad-CAM, HiRes-CAM, and Score-CAM achieve only $0.0349$--$0.0527$. This indicates that simple image-independent anatomical priors can outperform model-based attribution. The result is partly influenced by region size: the uniform baseline covers most of the image (mean area $0.7955$) and achieves mIoU $0.0997$. However, Mass-in-Box shows the same overall ordering, with the centre and lung priors achieving $0.1906$ and $0.1712$, respectively, suggesting that the advantage is not solely caused by region size. Overall, the results highlight strong anatomical and dataset-level spatial biases and show that syntactically valid or visually plausible grounding does not necessarily demonstrate image-specific localization.

\begin{figure}[t]
    \centering
    \includegraphics[width=0.9\textwidth]{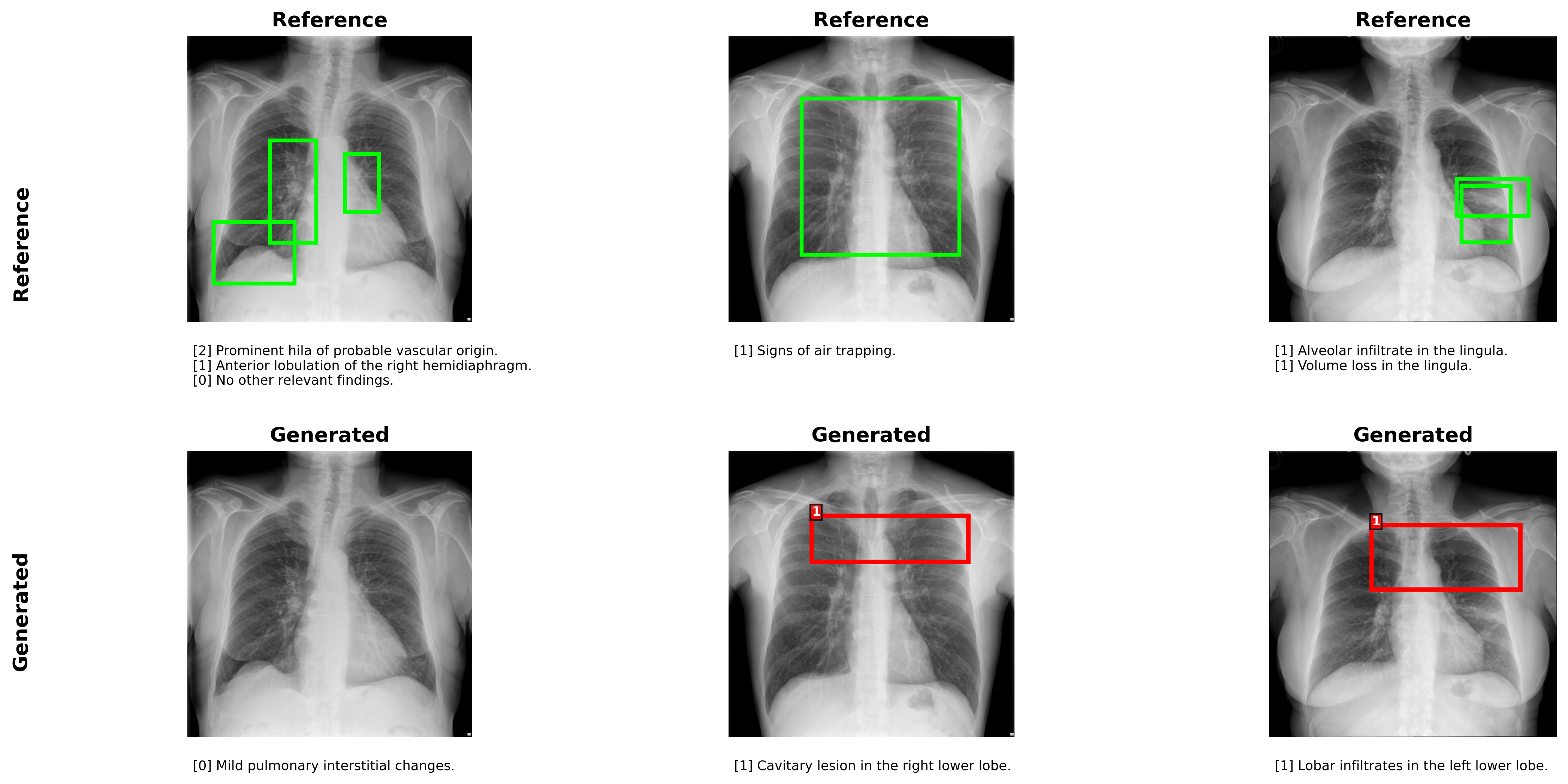}
    \caption{Comparison of reference and generated reports and bounding boxes.}
    \label{fig:comp1}
\end{figure}

Figure~\ref{fig:comp1} provides qualitative examples comparing the reference
and generated reports with their corresponding bounding boxes. The examples
show that the model can generate findings with spatial localisation, although
the predicted regions do not always align closely with the reference boxes.

\section{Ablation Study}
\label{sec:ablation}
\begin{table}[t]
\centering
\caption{Vision-language interface ablation. $\mathcal{R}$ is the ratio of mean image-specific residual norm to image-independent mean output norm; Cosine is mean pairwise cosine similarity between adapter outputs (lower is better). ROUGE-L and Uniq.\ are IU X-ray test results under sampled decoding and for Q-Former greedy decoding is used.}
\label{tab:adapter-ablation}

\resizebox{\columnwidth}{!}{%
\begin{tabular}{lrrrrrrl}
\toprule
Adapter & Params & $\mathcal{R}$ & Cosine & ROUGE-L & Uniq.\ (\%) & Outcome \\
\midrule
Q-Former (64 queries) & 12.6M & -- & 0.98 & 31.4 & 2.5 & unordered; no coords \\
MLP, 4-layer & 14.2M & 0.040 & 0.92 & 28.57 & 79.10 & representation collapse \\
MLP, 4-layer, LR $5\times10^{-4}$ & 14.2M & -- & 0.9997 & -- & -- & diverged \\
Linear, unnormalised & 1.57M & 0.098 & -- & -- & -- & visual norm swamps text \\
\textbf{Linear + LN + scale} & \textbf{1.58M} & \textbf{0.42} & \textbf{0.60} & \textbf{29.59} & \textbf{81.50} & \textbf{adopted} \\
\midrule
\multicolumn{7}{l}{\footnotesize Cosine $0.49$ --- image-specific separation exists upstream and is lost in the interface.} \\
\bottomrule
\end{tabular}%
}
\end{table}
\begin{table}[t]
\centering
\caption{Coordinate vocabulary size. Occurrences per token assume $6{,}217$
boxed findings; quantisation error is the worst case, $1/(N-1)$.}
\label{tab:coord-grid}
\begin{tabular}{lcccc}
\toprule
$N$ & Tokens & Occurrences/token & Quant.\ error & Note \\
\midrule
$100$ & $200$ & $\approx 31$  & $0.010$ & MAIRA-2\cite{bannur2024maira2groundedradiologyreport} ($72{,}226$ grounded) \\
$64$  & $128$ & $\approx 49$  & $0.016$ & --\\
$\mathbf{32}$ & $\mathbf{64}$ & $\mathbf{\approx 97}$ & $\mathbf{0.032}$ & adopted \\
$16$  & $32$  & $\approx 194$ & $0.067$ & error exceeds small-finding extent \\
\bottomrule
\end{tabular}
\end{table}
The results in Table~\ref{tab:adapter-ablation} show that the choice of
vision-language interface strongly affects the preservation of image-specific
information.
Rad-DINO patch features retain image-specific separation before adaptation
(mean cosine $0.49$), but poorly conditioned interfaces can destroy it. The
four-layer MLP collapses the representation ($\mathcal{R}=0.040$, cosine
$0.92$), while a higher learning rate ($5\times10^{-4}$) produces near-identical
outputs (cosine $0.9997$). The unnormalised linear projection retains more
variation ($\mathcal{R}=0.098$) but produces visual tokens $44.3\times$ larger
than text embeddings. The Q-Former is structurally unsuitable because its
unordered queries lack direct patch correspondence for coordinate prediction.
We therefore adopt a linear projection with LayerNorm and learnable scale,
which retains $\mathcal{R}=0.42$ and cosine $0.60$ using only $1.58$M parameters.
Notably, ROUGE-L alone would favour the Q-Former ($31.4$) despite only $2.5\%$
unique reports, highlighting the need for diversity and grounding measures.

The results in Table~\ref{tab:coord-grid} show a trade-off between spatial
precision and supervision per token. With
$6{,}217$ boxed findings, $100$ bins give error $0.010$ but only $\approx31$
occurrences per token, whereas $16$ bins give $\approx194$ occurrences but
coarser error ($0.067$). We adopt $32$ bins ($64$ tokens, $\approx97$
occurrences, error $0.032$) as a practical compromise. In contrast, MAIRA-2
uses $100$ bins with $72{,}226$ grounded findings, providing substantially more
supervision. Thus, learning accurate coordinate values remains challenging
when coordinate embeddings are learned from scratch alongside report text.
\paragraph{\textbf{Limitations}:}
\label{sec:limitations}
The main limitations are under-generation and weak visual localization. On PadChest-GR, generated reports average only 3.47 words compared
with 14.57 words in the references, contributing to low NLG scores. Predicted
grounding boxes also achieve a relatively low mIoU of approximately 0.11. In
addition, grounding is trained on the abnormal subset, limiting evaluation of
normal studies. Finally, CAM-based explanations provide spatial evidence but
do not establish causal dependence between image regions and generated findings.

\section{Conclusion}
\label{sec:conclusion}
We presented a parameter-efficient vision--language framework for chest X-ray report generation with explicit grounding and explainability auditing, combining frozen Rad-DINO features, spatial adaptation, and LoRA-adapted Qwen2.5-3B. Experiments on IU X-ray and PadChest-GR demonstrate its potential while revealing limitations in report completeness and localization. Future work will target multi-finding generation, stronger region-text alignment, and intervention-based grounding.

%
%
\bibliographystyle{splncs04}
\bibliography{mybibliography}
%




\end{document}